\documentclass[letterpaper, 10 pt, journal, twoside]{IEEEtran}

\IEEEoverridecommandlockouts
\usepackage{cite}
\usepackage{amsmath,amssymb,amsfonts}
\usepackage{graphicx}
\usepackage{todonotes}
\usepackage{array}
\usepackage{textcomp}
\usepackage{makecell}

\def\BibTeX{{\rm B\kern-.05em{\sc i\kern-.025em b}\kern-.08em
    T\kern-.1667em\lower.7ex\hbox{E}\kern-.125emX}}

\usepackage[bookmarks=false,
	pdfpagelayout=TwoPageRight,
	pdfpagemode=UseNone,
	breaklinks=true,
	pdftex,
	pdfauthor={Junsheng Ding, Yaoshi Luo, Yanbing Liu, Weihang Li, Benjamin Busam, Michael Beetz},
	pdftitle={SHEAR: Shaping Contact-Rich Assembly Policies with 1-DOF Compressive Force Feedback at Demonstration Time},
	pdfkeywords={Imitation Learning, Force Feedback, Contact-Rich Assembly},
]{hyperref}

\usepackage{listings}

\usepackage{booktabs}
\usepackage{multirow}

\usepackage{epstopdf}
\usepackage{subcaption}
\usepackage{comment}
\usepackage{balance}

\usepackage{enumitem}
\usepackage{placeins}

\usepackage{xcolor}
\usepackage{orcidlink}

\usepackage{hyperxmp}

\hypersetup{
    colorlinks=true,
    linkcolor=blue,
    urlcolor=blue,
    citecolor=blue
}

\usepackage[normalem]{ulem}

\newif\ifshowrevisions
\showrevisionsfalse          %

\definecolor{revnew}{RGB}{200,0,0}       %
\definecolor{revold}{RGB}{125,125,125}   %

\newcommand{\revtag}[1]{\textsuperscript{\color{revnew}\scriptsize\,[#1]}}

\newcommand{\rev}[2]{%
  \ifshowrevisions{\color{revnew}#2}\revtag{#1}\else#2\fi}

\usepackage{soul}

\newif\ifshowrevisionstwo
\showrevisionstwofalse
\newcommand{\revtwo}[2]{%
  \ifshowrevisionstwo{\color{revnew}#2}\revtag{#1}\else#2\fi}

\begin{document}

\title{SHEAR: Shaping Contact-Rich Assembly Policies with 1-DOF Compressive Force Feedback at Demonstration Time}

\author{
    Junsheng Ding,
    Yaoshi Luo,
    Yanbing Liu,
    Weihang Li,
    Benjamin Busam,
    and Michael Beetz
    \thanks{J. Ding and M. Beetz are with the Institute for Artificial Intelligence, University of Bremen, Bremen, Germany (e-mail: jding@uni-bremen.de).}
    \thanks{J. Ding, Y. Luo, Y. Liu, W. Li, and B. Busam are with the Technical University of Munich, Germany; TUM School of Engineering and Design, Department of Aerospace and Geodesy, Chair of Photogrammetry and Remote Sensing (e-mail: weihang.li@tum.de).}
    \thanks{W. Li and B. Busam are also with the Munich Center for Machine Learning (MCML), Munich, Germany.}
    \thanks{Corresponding authors: Junsheng Ding and Weihang Li.}
    \thanks{\copyright\ 2026 IEEE. Personal use of this material is permitted. Permission from IEEE must be obtained for all other uses, in any current or future media, including reprinting/republishing this material for advertising or promotional purposes, creating new collective works, for resale or redistribution to servers or lists, or reuse of any copyrighted component of this work in other works.}
}

\markboth{IEEE Robotics and Automation Letters. Preprint Version. Accepted December, 2026}
{Ding \MakeLowercase{\textit{et al.}}: SHEAR}

\maketitle

\begin{abstract}
In contact-rich assembly, the quality of a learned policy is bounded
by the demonstrations it is trained on, yet \rev{AE.1/R19.1}{the SpaceMouse, the
common interface for collecting them, provides no operator-side force
feedback, so} the demonstrations fail to capture the force-regulated behavior
on which task success depends. We address this with \textbf{SHEAR}, a
compressive force rendering mechanism that extends the SpaceMouse with an
open-source \$50 1-DOF haptic knob \rev{AE.1/R19.1}{while retaining its low
cost and portability}: the contact force is projected onto the commanded
motion direction and rendered as resistance on the knob that also sets the
progression\rev{AE.1/AE.2/R19.1}{, closing a kinesthetic loop}. \rev{AE.3/R6.1/R19.2}{We
validate SHEAR on tight-clearance, high-friction peg-in-hole insertion} by
fine-tuning a simulation-trained policy on 30 SHEAR demonstrations gathered in
10~minutes. The fine-tuned
policy reaches 25\% higher success rates at consistently lower contact forces
than with SpaceMouse demonstrations, persisting across unseen sizes,
cross-section contact regimes, and fine-tuning objectives. To characterize
stalling as the dominant insertion failure, we propose the Stall Contact Ratio
(SCR), which shows that the force-regulated behavior transfers from SHEAR
demonstrations to the policy, reducing stalling by 89\% in demonstrations and
40\% in the policy. Project page: \url{https://jdi-5701.github.io/SHEAR}.
\end{abstract}


\section{Introduction}\label{sec:introduction}

Contact-rich assembly tasks require a robotic manipulation capability that regulates motion in response to contact force, which varies with sub-millimeter geometry changes~\cite{noseworthy2025forge, liu2025factr, liu2025forcemimic}, with tight-clearance, high-friction peg-in-hole insertion as a demanding and representative instance.
This capability must be present in the human operator during
teleoperated demonstration before a robot can learn it, and exercising
it depends on haptic feedback that lets the operator perceive contact
during collection~\cite{nitsch2013meta, pacchierotti2023cutaneous}.
Force is the critical signal: in a tight, high-friction insertion,
it indicates the direction of lowest resistance along which the peg
can advance, information that vision\rev{R3.5}{, even with today's strong
pose estimation, tracking, reconstruction and language-guided
grasping~\cite{sun2025aerial, sun2026language4d, sun2026diffusion,
zhang2026sparsegrasp},} cannot supply.
Without it, an operator cannot perceive contact during demonstration,
causing stalling during insertion. The resulting demonstrations
systematically lack force-regulated behavior, and policies trained
on such data inherit the same failure.

Robot learning methods increasingly rely on human demonstrations
at scale. 
The SpaceMouse has accordingly become popular for demonstration
collection~\cite{chi2025diffusion, luo2025precise, jiang2024transic}
through its low cost, compactness, and portability, but it provides
no force feedback.
Existing force-feedback interfaces~\cite{liu2025factr, ZhangH-RSS-25,
li2025haptic} provide it through dedicated hardware that replaces the
SpaceMouse pipeline, discarding its advantages.

\begin{figure}[t]
    \centering
    \includegraphics[width=1.0\linewidth]{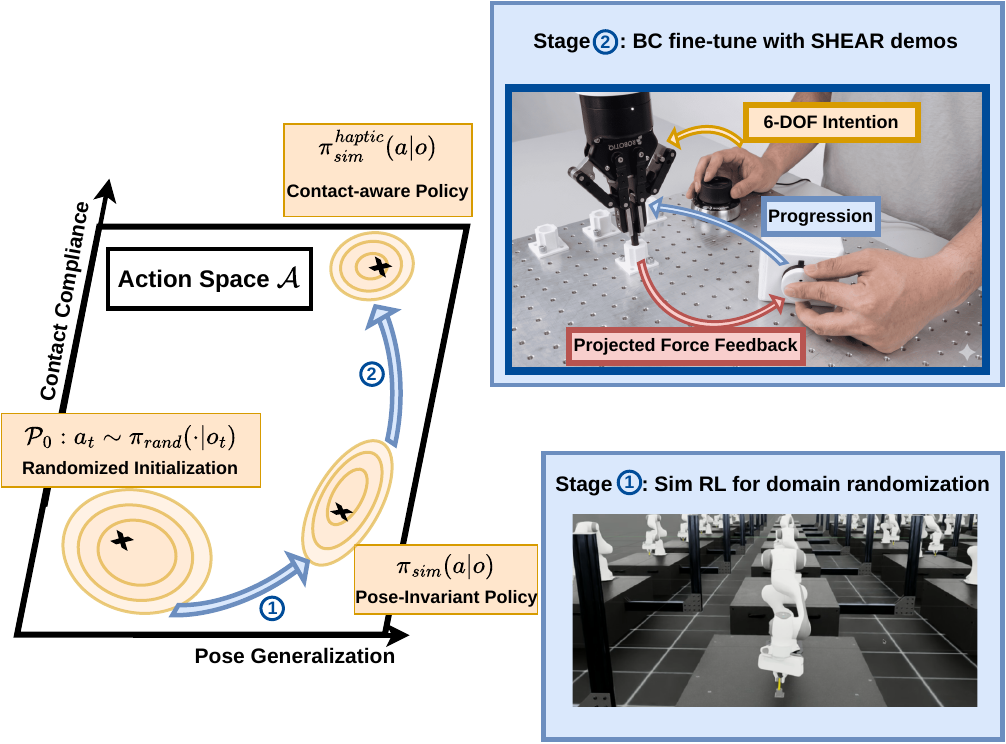}
    \caption{Two-stage pipeline for contact-rich assembly. Stage 1
(right bottom) yields $\pi_{\mathrm{sim}}$, a pose-invariant
policy generalizable across randomized hole locations and initial
offsets. Stage 2 (right top) yields
$\pi_{\mathrm{sim}}^{\mathrm{haptic}}$, a contact-aware policy
refined on SHEAR-collected demonstrations. SHEAR augments
SpaceMouse direction commands with knob-based progression
and projected contact force feedback. Left: policy evolution in
action space along pose generalization and contact compliance axes.}
    \label{fig:teaser}
\end{figure}

We present \textbf{SHEAR} (\textbf{S}hear-\textbf{H}aptic
\textbf{E}xtension for \textbf{A}ction \textbf{R}egulation), a compressive
force rendering mechanism that
\rev{AE.1/R6.3/R19.1}{adds continuous resistive force feedback to
SpaceMouse-based demonstration collection with a \$50 1-DOF haptic knob,
preserving the setup's low cost, compact form and desk-side deployment.}
\rev{AE.2/R2.1/R6.1}{SHEAR renders the contact force along the commanded motion
direction as a resistive torque on the knob that also sets the progression,
closing a kinesthetic loop at the operator's hand with a single added channel.}

\rev{R6.4}{We pair SHEAR with a lightweight two-stage sim-to-real pipeline
that injects the compliant behaviour of SHEAR demonstrations into a
simulation-trained policy via behavioral cloning (BC), while keeping
real-world deployment inexpensive (Fig.~\ref{fig:teaser}).}

\medskip
\noindent
We ask the central \textbf{research question}: \rev{AE.1/R19.1}{can SHEAR, a
haptic knob added to the SpaceMouse, close a kinesthetic loop that puts
force-regulated behaviour into the demonstrations and, through them, into the
policies trained on them?}
We investigate this through three hypotheses:
\begin{enumerate}[leftmargin=*, nosep, label=\textbf{H\arabic*:}]
  \item SHEAR improves demonstration success on high-friction
      insertion over a standard SpaceMouse.
  \item SHEAR demonstrations yield better policies across
        sizes, friction, and geometry.
  \item This advantage persists across behavior cloning fine-tuning
        objectives, indicating the improvement originates in the
        demonstrations rather than the training recipe.
\end{enumerate}

\smallskip
\noindent
In summary, our contributions are:
\begin{enumerate}[leftmargin=*, nosep, label=\textbf{C\arabic*:}]
  \item \rev{AE.1/R19.1}{\textbf{SHEAR}, a compressive force rendering mechanism
         that extends the SpaceMouse with an open-source, robot-agnostic,
         desk-side \$50 1-DOF haptic knob, closing a kinesthetic loop at the
         operator's hand.}
  \item \rev{AE.3/R6.1/R19.2}{Empirical evidence at both demonstration and policy level,
        from an operator study and autonomous trials over nine objects
        spanning size, friction and cross-section under three BC objectives,
        that SHEAR demonstrations yield about 25\% higher policy success at
        lower contact forces than SpaceMouse demonstrations on high-friction
        insertion.}
  \item The \textbf{Stall Contact Ratio (SCR)}, a new behavioral
        metric quantifying sustained contact without displacement
        progress, capturing the dominant failure mode in high-friction
        insertion as a complement to standard success rate and contact
        force measures.
\end{enumerate}

All firmware, hardware files, and software are open-sourced at \url{https://github.com/JDi-5701/SHEAR}.

\section{Related Work}\label{sec:related_work}

\subsection{Force and Tactile Signals in Policy Learning}

A growing body of work integrates force and tactile signals
into manipulation policy learning.
Force enters policy learning in three roles: as a conditioning
and reward signal in reinforcement learning~\cite{noseworthy2025forge},
as part of the action output in imitation learning~\cite{liu2025forcemimic,
hou2025adaptive}, and as an
observation alongside vision and proprioception~\cite{liu2025factr}\rev{R3.5}{~\cite{zhang2026craft,
prasad2025multimodal}}.

\rev{AE.1/R19.1}{Across these roles, force is consumed by the policy at execution
time and learned from demonstrations in which the operator feels the
contact, either directly through the tool~\cite{liu2025forcemimic,
hou2025adaptive} or through force-feedback teleoperation~\cite{liu2025factr,
zhang2026craft}. SHEAR brings this to
SpaceMouse-based collection, so that the force-regulated behavior these
policies depend on is present in the demonstrations.}

\subsection{Sim-to-Real Transfer for Contact-Rich Assembly}

Reinforcement learning in simulation is a common approach for
training contact-rich assembly policies~\cite{tang2023industreal,
tang2024automate}, but sim-trained policies
remain optimized under contact models without real-world friction
and deformation, producing insertion failures absent from
simulation. %
\rev{R2.2}{Prior work closes this gap with human corrections made while the
policy executes~\cite{jiang2024transic, luo2025precise,
mandlekar2020human}: the policy learns correct contact behavior from the
human's corrections, and for contact-rich tasks an intervention made with
force feedback carries compliant, corrective behavior that vision-only
teleoperation does not. We adopt the offline approach: a small set of
real-world demonstrations grounds the policy in real contact dynamics, and
SHEAR additionally injects the force-regulated behavior that
simulation-based training, including force-aware
rewards~\cite{noseworthy2025forge}, does not provide.}

\subsection{Demonstration Interfaces and Force Feedback}

\rev{AE.1/R6.2/R19.1/R19.3}{Operator-side force feedback is necessary for compliant,
corrective behaviour in contact-rich teleoperation, lowering the applied
contact forces~\cite{nitsch2013meta, pacchierotti2023cutaneous}, and in
demonstration collection it improves the policies trained on the recorded
data~\cite{cuan2024leveraging, tan2026hapcompass}. This advantage comes from
the mechanical coupling that force feedback establishes between the
operator's motion and the contact; cue-based modalities, vibrotactile,
auditory or visual, act only as sensory substitution and leave that coupling
open~\cite{prewett2012metaanalysis, ferro2023cutaneous,
pacchierotti2023cutaneous}.}
The SpaceMouse, widely adopted for both offline demonstration
collection and online correction~\cite{chi2025diffusion,
luo2025precise, jiang2024transic}, provides no
operator-side force feedback.

\rev{AE.1/R3.4/R6.3/R19.1}{Grounded multi-degree-of-freedom haptic devices such as the
omega.7\footnote{\url{https://www.forcedimension.com/products/omega}} provide this feedback most completely,
but their cost and fixed base limit their use for demonstration collection at
scale. Low-cost interfaces such as leader arms~\cite{liu2025factr} and
wearable gloves~\cite{ZhangH-RSS-25} retain force rendering but replace the
collection interface. Consumer VR controllers~\cite{li2025haptic,
cuan2024leveraging} and wearable directional displays~\cite{tan2026hapcompass}
keep the low cost, portability and kinematic independence of a handheld input
device, but convey the contact force through another modality, a sensory
substitution that gives up the mechanical coupling between the operator's
motion and the contact.}

\rev{AE.1/R6.3/R19.1/R19.3}{SHEAR keeps the kinesthetic loop, letting the operator
control the progression and feel the contact as fingertip shear on the same
knob, while keeping the low cost, portability and kinematic independence of
the SpaceMouse it extends.}

\section{SHEAR: Haptic-Augmented Demonstration Interface}
\label{sec:interface}

\begin{figure}[t]
    \centering
    \includegraphics[width=1\linewidth]{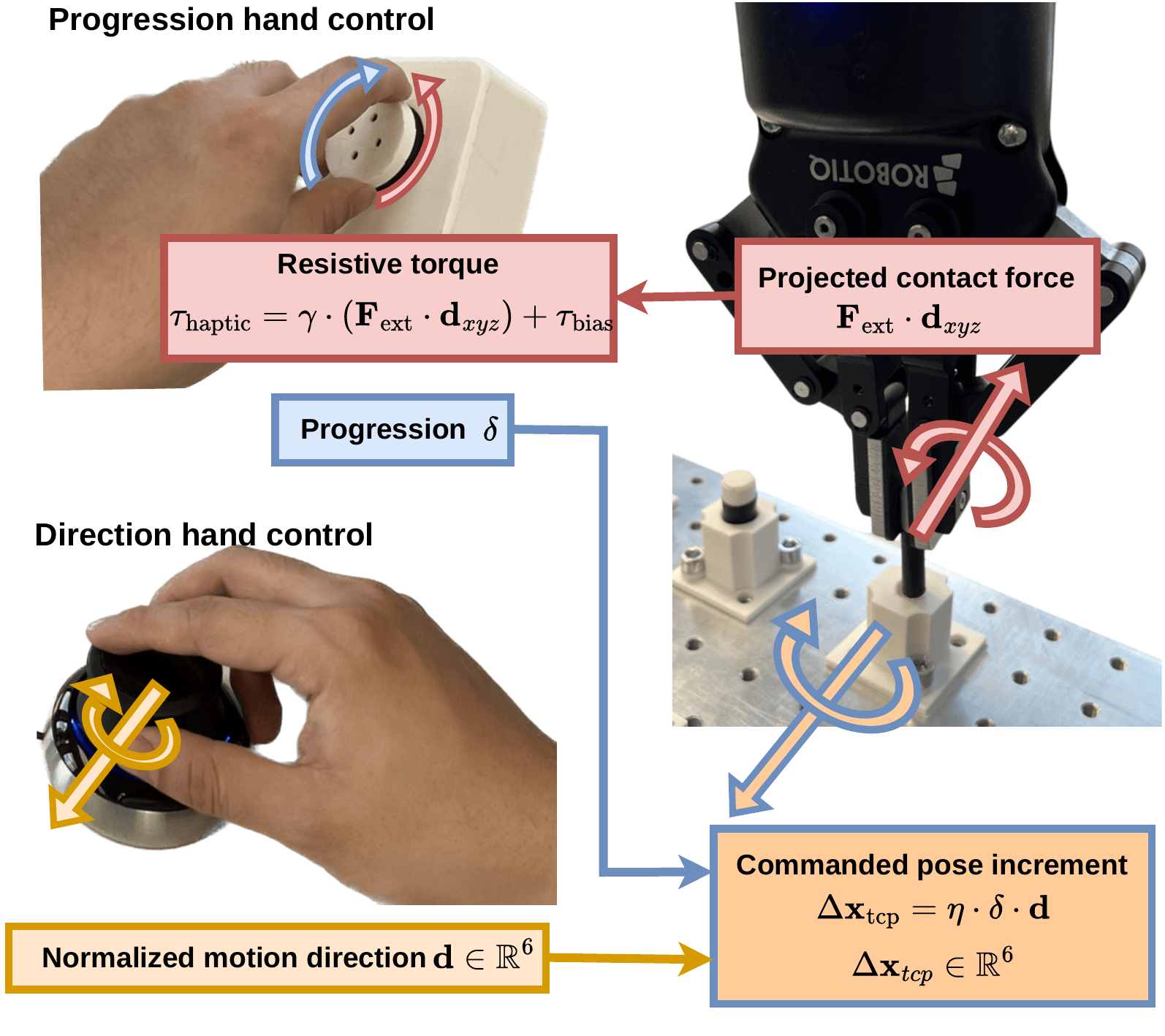}
    \caption{Decoupled bilateral teleoperation architecture. The 
SpaceMouse (bottom left) specifies the normalized motion direction 
$\mathbf{d}$; the haptic knob (top left) controls step length via 
angular displacement $\Delta\theta$ and renders the contact wrench 
$\mathbf{W}_{\mathrm{ext}}$ projected onto $\mathbf{d}$ as resistive 
torque $\tau_{\mathrm{haptic}}$. The two inputs compose the TCP 
pose increment $\Delta\mathbf{x}_{\mathrm{tcp}}$.}
    \label{fig:teleoperation}
\end{figure}

\rev{AE.2/R2.1/R6.1/R6.2}{SHEAR extends the SpaceMouse with a 1-DOF haptic knob that
renders compressive force feedback (Fig.~\ref{fig:teleoperation}),
representing the resistance along the commanded motion direction.
Compressive force rendering is designed on the observation that, although the
SpaceMouse commands the robot TCP in all six degrees of freedom, the operator
commands only one motion direction at a time. The knob sets the progression
along this direction and renders the continuous resistive torque, so command
and feedback share one degree of freedom, forming a kinesthetic loop through
which the operator feels the resistance to the advance and adjusts
compliantly.}

Concretely, the operator uses one hand on the SpaceMouse to
specify the motion direction $\mathbf{d}$ (the \emph{direction
hand}), and the other on the knob to control the step length
$\delta$ while feeling the rendered resistance through fingertip
shear (the \emph{progression hand}, Fig.~\ref{fig:teleoperation}).
The two inputs compose the TCP pose increment for the Cartesian
impedance controller; the contact force is rendered as torque
$\tau_{\mathrm{haptic}}$ on the knob.

\subsection{Forward Path: Decoupled Motion Command}
\label{sec:forward}

In standard SpaceMouse teleoperation,
the raw device signal $\mathbf{s} \in [-1, 1]^6$ directly specifies a task-space pose increment,
encoding both the direction and magnitude of the commanded velocity in a single 6-DOF output,
which SHEAR decomposes into direction and progression.

The direction hand specifies the motion direction via the SpaceMouse.
The raw signal is normalized to a unit vector:
\begin{equation}
    \mathbf{d} =
    \begin{cases}
        \mathbf{s} / \|\mathbf{s}\| & \text{if } \|\mathbf{s}\| > s_{\min}, \\
        \mathbf{0} & \text{otherwise},
    \end{cases}
    \label{eq:direction}
\end{equation}
where $s_{\min}$ is a deadzone threshold that rejects drift and unintentional input.

The progression hand controls the step length $\delta$
through the angular position $\theta \in [0, \theta_{\max}]$ of the haptic knob.
The rotational range is partitioned into two functional zones
by an engagement threshold $\theta_{\mathrm{eng}}$:
\begin{equation}
    \delta =
    \begin{cases}
        0 & \text{if } \theta < \theta_{\mathrm{eng}}, \\[4pt]
        \displaystyle\frac{\theta - \theta_{\mathrm{eng}}}{\theta_{\max} - \theta_{\mathrm{eng}}} & \text{otherwise}.
    \end{cases}
    \label{eq:steplength}
\end{equation}
In the \emph{sensing zone} ($\theta < \theta_{\mathrm{eng}}$),
the knob renders force feedback (Section~\ref{sec:feedback})
but produces no robot motion ($\delta = 0$),
allowing the operator to perceive the current contact state
before committing to further insertion.
In the \emph{engagement zone} ($\theta \geq \theta_{\mathrm{eng}}$),
the step length increases linearly with $\theta$
and the robot advances along $\mathbf{d}$.
The commanded pose increment is:
\begin{equation}
    \Delta \mathbf{x}_{\mathrm{tcp}} = \eta \cdot \delta \cdot \mathbf{d},
    \label{eq:decouple}
\end{equation}
where $\eta$ is a task-specific scaling factor.

\subsection{Feedback Path: Compressive Force Rendering}
\label{sec:feedback}

The contact force $\mathbf{F}_{\mathrm{ext}} \in \mathbb{R}^3$
between the robot TCP and the workpiece is projected onto the translational
motion direction chosen by the direction hand and rendered as a single scalar
resistive torque on the haptic knob, so that the progression hand feels the
force opposing the intended motion:
\begin{equation}
    \tau_{\mathrm{haptic}} = \gamma \cdot (\mathbf{F}_{\mathrm{ext}} \cdot \mathbf{d}_{xyz}) + \tau_{\mathrm{bias}},
    \label{eq:haptic}
\end{equation}
where $\mathbf{d}_{xyz} \in \mathbb{R}^3$ is the translational component of the motion direction $\mathbf{d}$,
$\gamma$ is the feedback gain,
and $\tau_{\mathrm{bias}}$ compensates for the motor's internal friction.
The rotational components of the contact wrench are excluded from the projection;
for chamfered peg insertion,
the translational contact forces carry the primary information
about insertion progress and lateral misalignment.
\rev{AE.2/R2.1/R3.1}{Since the knob renders a single scalar, folding the moment
into it would mix quantities of different units and leave the operator unable
to tell translational from rotational resistance.}

Upon entering the engagement zone ($\theta \geq \theta_{\mathrm{eng}}$),
a high-frequency vibrotactile signal $v_{\mathrm{eng}}$
is superimposed on the rendered torque,
providing a tactile confirmation that the robot is actively advancing.
The total torque command to the motor is:
\begin{equation}
    \tau_{\mathrm{cmd}} = \tau_{\mathrm{haptic}} + v_{\mathrm{eng}},
    \label{eq:torque_cmd}
\end{equation}
where $v_{\mathrm{eng}} = 0$ in the sensing zone.

\begin{figure}[t]
    \centering
    \includegraphics[width=0.9\linewidth]{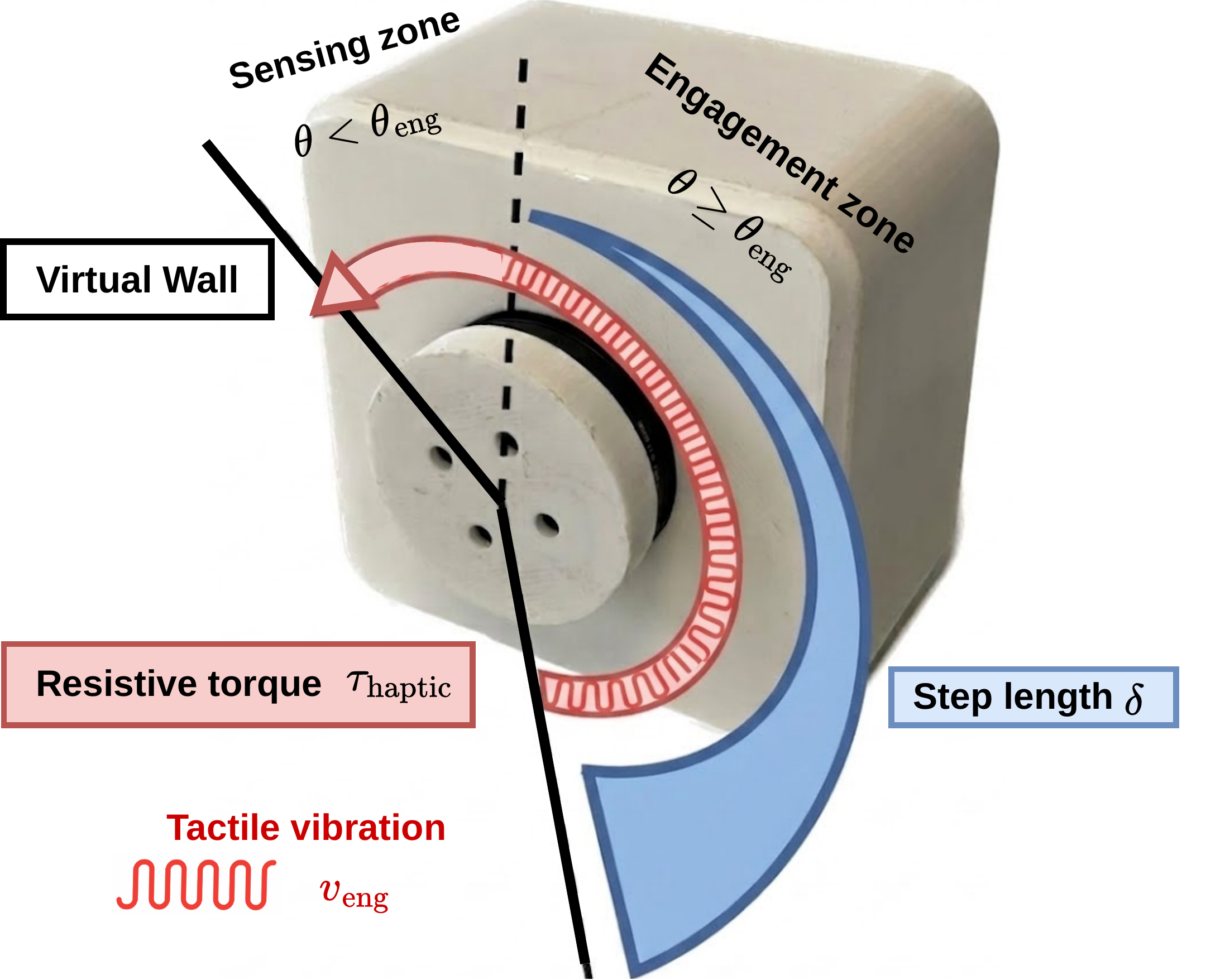}
    \caption{FOC-controlled haptic knob. The rotational range is 
partitioned into a sensing zone (no motion command) and a 
linear throttle zone (motion command proportional to angle). 
Contact force is rendered as resistive torque throughout both 
zones, with a tactile vibration on zone transition, rendered by a direct-drive BLDC motor.}
    \label{fig:knob_detail}
\end{figure}

\subsection{Hardware and System Integration}
\label{sec:hardware}

We adopt the rotating knob form because the resistive torque is felt as fingertip shear, %
which activates the Ruffini endings \rev{AE.1/R3.4/R6.3}{that sense continuous tangential force}~\cite{johansson2009coding}.
To exploit this sensitive perceptual channel, the actuator must render torque at high fidelity. The direct-drive FOC design below provides this: gearless transmission removes backlash, and FOC gives torque that is linear in the control signal.

The knob hardware (Fig.~\ref{fig:knob_detail}) follows the
Field-Oriented Controlled (FOC) 1-DOF teleoperation design
introduced in~\cite{Ding24-HapticKnob}, summarized here for
reproducibility: a gimbal-grade BLDC motor (GBM2804,
0.124\,Nm peak torque) in gearless direct-drive configuration,
a 12-bit magnetic encoder (AS5600), and an ESP32 microcontroller
running FOC at 200\,Hz on the open-source SimpleFOC
platform~\cite{simplefoc2022}. With FOC's Park--Clarke
decomposition producing torque proportional to the control
signal and direct drive eliminating gear backlash, the
commanded force reaches the fingertip with high haptic
transparency.
The knob communicates with the host PC over UDP at 80\,Hz,
wrapped through a ROS\,2 interface for the teleoperation pipeline;
this rate provides sufficient oversampling of quasi-static contact
forces at the 15\,Hz policy execution rate
(Section~\ref{sec:sim}). A deadband and a first-order low-pass
filter suppress high-frequency oscillations from end-effector
vibrations.

The total hardware cost is approximately \$50, with a 3D-printed
enclosure. Complete hardware design files, firmware, and the
UDP-based ROS\,2 teleoperation software are released with the
code.

\section{Two-Stage Sim-to-Real Policy Training}
\label{sec:method}

We address tight-clearance, high-friction peg-in-hole insertion,
where contact dynamics mismatch between simulation and reality
is the dominant failure mode.
We first train a base policy in simulation for pose generalization
(Section~\ref{sec:sim}), then refine its contact-phase behavior
via offline BC fine-tuning on real-world demonstrations
(Section~\ref{sec:bc}).
\subsection{Problem Formulation}
\label{sec:problem}

We formulate the insertion task as a partially observable
Markov decision process.
The policy operates on task-space observations
\begin{equation}
    o_t = \bigl[\, \Delta p_t,\; p_t^{\mathrm{tcp}},\;
           p_t^{\mathrm{hole}},\;
           q_t^{\mathrm{tcp}},\; q_t^{\mathrm{hole}},\;
           F_t^{\mathrm{tcp}},\; a_{t-1} \bigr]
    \;\in\; \mathbb{R}^{26},
    \label{eq:obs}
\end{equation}
comprising the TCP-to-hole offset $\Delta p_t$, TCP and hole poses
($p^{\mathrm{tcp}}, p^{\mathrm{hole}}, q^{\mathrm{tcp}}, q^{\mathrm{hole}}$),
contact force $F_t^{\mathrm{tcp}}$, and the previous action $a_{t-1}$.
The hole position provided to the policy is perturbed by up to 1\,mm
to model the pose estimation error typical of visual localization
pipelines used in real-world
deployment~\cite{tang2024automate},
applied consistently in both simulation and real-world
evaluation.
The action $a_t \in \mathbb{R}^6$ specifies a task-space pose
increment (3-axis translation and 3-axis rotation),
executed by a Cartesian impedance controller with translational
stiffness $\mathrm{diag}(500, 500, 250)$\,N/m, rotational stiffness
$\mathrm{diag}(200, 200, 200)$\,Nm/rad, and critical damping.
The commanded equilibrium pose is $x_d = x + a_t$, and these
stiffness values are identical across simulation and real-world
deployment.

The policy $\pi_\theta(a \mid o)$ is parameterized as a conditional
Gaussian with learned mean and log-standard-deviation,
mapping observations to continuous actions.
The learning objective is decomposed into two sequential stages:
\begin{align}
    \pi_{\mathrm{sim}} &= \arg\max_\pi \;
        \mathbb{E}_{\tau \sim \pi,\, \mathcal{M}_{\mathrm{sim}}}
        \bigl[ R(\tau) \bigr],
        \label{eq:stage1} \\
    \pi_{\mathrm{real}} &= \arg\min_\pi \;
        \mathbb{E}_{(o,a) \sim \mathcal{D}_{\mathrm{real}}}
        \bigl[ \ell(\pi, a \mid o) \bigr],
        \quad \pi \leftarrow \pi_{\mathrm{sim}},
        \label{eq:stage2}
\end{align}
where $R(\tau) = \sum_t r_t$ is the cumulative episodic reward
under simulated dynamics $\mathcal{M}_{\mathrm{sim}}$,
and $\ell$ denotes a supervised learning objective
over the demonstration dataset $\mathcal{D}_{\mathrm{real}}$.
Stage 1 yields a pose-invariant base $\pi_{\mathrm{sim}}$;
Stage 2 initializes from $\pi_{\mathrm{sim}}$ and refines its
contact-phase action distribution on demonstrations.

\subsection{Reinforcement Learning for Pose Generalization}
\label{sec:sim}

We train the simulation policy using Soft Actor-Critic
(SAC)~\cite{haarnoja2018soft} within the IndustReal
framework~\cite{tang2023industreal} in NVIDIA Isaac Sim,
using the Franka Panda robot model provided by the framework.
The actor and critic are MLPs of comparable scale to the IndustReal policies, whose hyperparameters we adopt.
Training uses 64 parallel environments on a single NVIDIA A5000 GPU
and completes in approximately 8\,hours.
The policy operates at 15\,Hz within a 120\,Hz simulation loop.

At the start of each episode, the hole is placed randomly within a
$20 \times 20 \times 5$\,cm workspace region
with $\pm 10^\circ$ rotational variation (roll, pitch, yaw).
The robot is then initialized 3\,cm above the hole in an aligned
configuration,
after which an additional random perturbation of $\pm 1$\,cm in the
horizontal plane and $\pm 10^\circ$ in rotation is applied,
simulating imperfect pre-positioning from an upstream localization
pipeline. We refer to this perturbation as the \emph{initial offset
distribution}, which is reused for demonstration collection
(Section~\ref{sec:bc}) and policy evaluation (Section~\ref{sec:experiments}).

We use the IndustReal~\cite{tang2023industreal} reward structure
(multi-scale keypoint guidance, engagement bonus, and goal-pose
success bonus) and add a force penalty above a safety threshold,
following the principle of FORGE~\cite{noseworthy2025forge}; this
serves as the RL-side force-aware baseline against which the BC
fine-tuning is later compared.

The resulting policy converges at approximately 80\% success rate
on the IndustReal default asset set in simulation. The simulator's
rigid-body contact model does not reproduce the stick-slip dynamics
that arise in real-world assembly with compliant or wrapped contact
surfaces, motivating the contact-phase refinement below.
The simulation policy is trained on a Franka Panda and deployed on
a KUKA iiwa; since this work focuses on peg-hole contact dynamics
and both platforms share the same task-space impedance control
interface, joint-level dynamics are abstracted from the policy for direct sim-to-real transfer.

\subsection{Behavioral Cloning for Contact Refinement}
\label{sec:bc}

To correct contact-phase behavior without sacrificing the pose
generalization acquired in simulation, we fine-tune the pre-trained
SAC actor network on a small set of real-world human demonstrations,
rather than continued reinforcement learning on the real system.
Human demonstrations directly encode contact strategies such as
force modulation and corrective adjustments, which would require
extensive online exploration to discover via real-world RL.
As we show in Section~\ref{sec:experiments},
the quality of these strategies depends critically on the
demonstration collection interface.

\paragraph{Demonstration data.}
As few as 30 demonstration trajectories are collected via
teleoperation at a single fixed hole location on the real robot
(see Section~\ref{sec:interface} for the collection interface).
Each demonstration begins from the initial offset distribution
defined in Section~\ref{sec:sim}.
Generalization to unseen hole positions is inherited entirely from
the simulation-trained policy.

\paragraph{Fine-tuning procedure.}
We perform lightweight behavioral cloning refinement:
the pre-trained SAC actor $\pi_\theta$ is updated by minimizing the
negative log-likelihood
over the demonstration dataset
$\mathcal{D}_{\mathrm{real}} = \{(o_i, a_i)\}_{i=1}^{N}$:
\begin{equation}
    \mathcal{L}_{\mathrm{NLL}} = -\frac{1}{N} \sum_{i=1}^{N}
        \log \pi_\theta(a_i \mid o_i).
    \label{eq:nll}
\end{equation}
Since the SAC actor is parameterized as a conditional Gaussian with
learned mean and log-standard-deviation,
this amounts to maximum likelihood estimation under the demonstration
distribution.
No architectural change is required, and both the mean and log-std
heads are updated so that the policy learns the precision of
demonstrated actions in addition to their mean.
Fine-tuning uses 400 gradient steps with batch size 1024 and learning rate $10^{-5}$,
completing in under 30\,seconds on an NVIDIA Quadro RTX 4000.
These values are chosen to inject contact-phase behavior while
keeping the sim-trained pose generalization intact: longer
fine-tuning degrades pose generalization in our experiments.

Two natural alternatives were evaluated and found ineffective:
injecting demonstrations into the SAC replay buffer for continued
RL training led to policy collapse due to distributional mismatch
between human and RL-generated data; 
training from scratch on the same 30 demonstrations achieved 0\%
success on hole positions outside the demonstration set, which
are covered by the sim-trained pose randomization.

\section{Experiments}
\label{sec:experiments}

\rev{AE.3/R3.1/R6.1/R19.2}{We evaluate whether SHEAR improves performance from
demonstration collection through autonomous policy execution, on
tight-clearance, high-friction peg-in-hole insertion as a representative
task. Such tasks are widespread in industrial assembly, for example O-ring
seating and interference fits, and are challenging because the contact is
stick-slip: a compliant, high-friction surface in a sub-millimetre clearance,
where the operator has to feel the resistance and advance in the lateral
direction of least resistance to avoid stalling. Rigid-body simulators do not
model this regime, so the behaviour it demands has to come from real
demonstrations.} We first assess operator demonstration success
under force feedback (\S\ref{sec:exp_operator}), then measure
downstream policy success across object sizes, friction
conditions, and cross-geometry (\S\ref{sec:exp_policy}), and
finally verify that the advantage is consistent across training
objectives (\S\ref{sec:exp_objectives}). To complement aggregate
success rates, we introduce the Stall Contact Ratio
(\S\ref{sec:insertion_behavior}), which quantifies the dominant
failure mode of high-friction insertion at both demonstration
and policy levels.

\subsection{Experimental Setup}
\label{sec:exp_setup}

\subsubsection{Hardware Platform}
\label{sec:hardware_platform}
All real-world experiments use a KUKA iiwa 7 robot arm with an ATI
AXIA 80 force-torque sensor and a Robotiq 2F-85 parallel
gripper\rev{R6.1}{, which holds the peg closed throughout insertion}.
The robot is controlled at 1000\,Hz through the Fast Research
Interface (FRI) using the Cartesian impedance controller in
Section~\ref{sec:method}, while the policy runs at 15\,Hz.
For demonstration collection, operators use either a standard
SpaceMouse or the SHEAR interface
(Section~\ref{sec:interface}).

\subsubsection{Objects}
\label{sec:objects}

\begin{figure}[t]
    \centering
    \includegraphics[width=\linewidth]{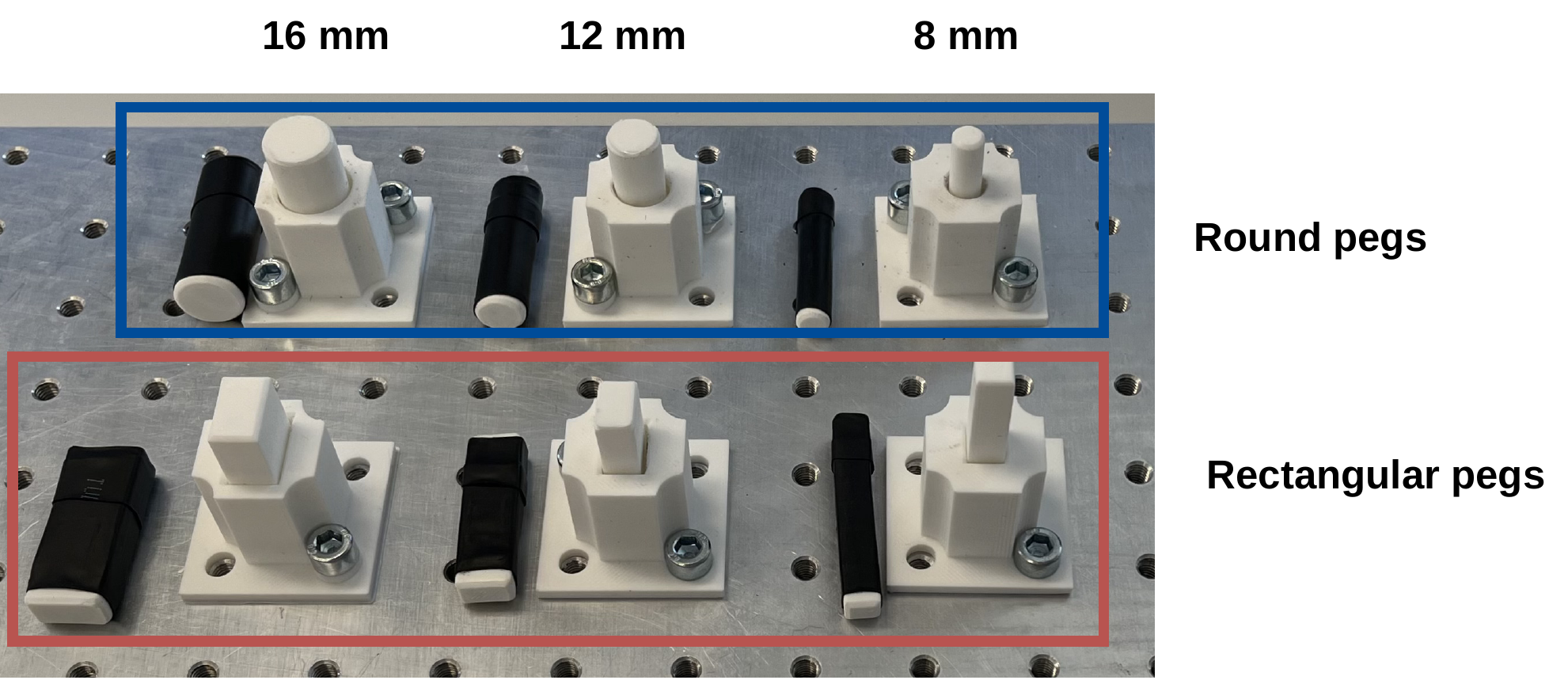}
    \caption{Object set used in all experiments, spanning low- to 
high-difficulty insertion. Top: round pegs (3 sizes $\times$ 
$\mu_{\mathrm{low}}$ and $\mu_{\mathrm{high}}$). Bottom: 
rectangular pegs (3 sizes, $\mu_{\mathrm{high}}$ only). White: 
bare PLA ($\mu_{\mathrm{low}}$). Black: heat-shrink wrapped 
($\mu_{\mathrm{high}}$).}
    \label{fig:objects}
\end{figure}

\rev{AE.3/R6.1/R19.2}{All peg-hole pairs follow the
IndustReal~\cite{tang2023industreal} specification (standardized chamfer,
nominal clearance $<$0.5\,mm) for comparability with prior
work~\cite{tang2024automate, noseworthy2025forge}: 6 pegs in three sizes
(8, 12, 16\,mm) and two cross-sections (round, rectangular), plus a
high-friction variant of the same geometries, wrapped in polyolefin
heat-shrink tubing to produce stick-slip contact. Together the set has 9
objects in three groups of increasing difficulty (Fig.~\ref{fig:objects}):}
\begin{itemize}[leftmargin=*, nosep]
\item \textbf{Round, $\mu_{low}$} (8, 12, 16\,mm): bare PLA.
    Varies size.
\item \textbf{Round, $\mu_{high}$} (8, 12, 16\,mm):
    heat-shrink wrapped. Varies size + friction.
\item \textbf{Rect, $\mu_{high}$} (8, 12, 16\,mm): rectangular cross-section contact regime. Varies size + friction + geometry.
\end{itemize}

\subsection{Operator Study}
\label{sec:exp_operator}
\paragraph{Protocol.}
Five participants each collected 30 demonstrations per interface
(10 per size on \rev{AE.3/R3.2}{wrapped Round, $\mu_{high}$}) at a
fixed hole location. Interface order was counterbalanced across
participants. Prior to data collection, each participant trained on
a loose-fitting peg until proficient with both interfaces.
\rev{AE.3/R3.2}{None of the participants had prior teleoperation
experience.}
All participants were adult volunteers performing non-invasive
teleoperation tasks with no sensitive or identifiable data collected;
the study is therefore exempt from formal ethics approval.

\begin{figure}[t]
    \centering
    \includegraphics[width=0.9\linewidth]{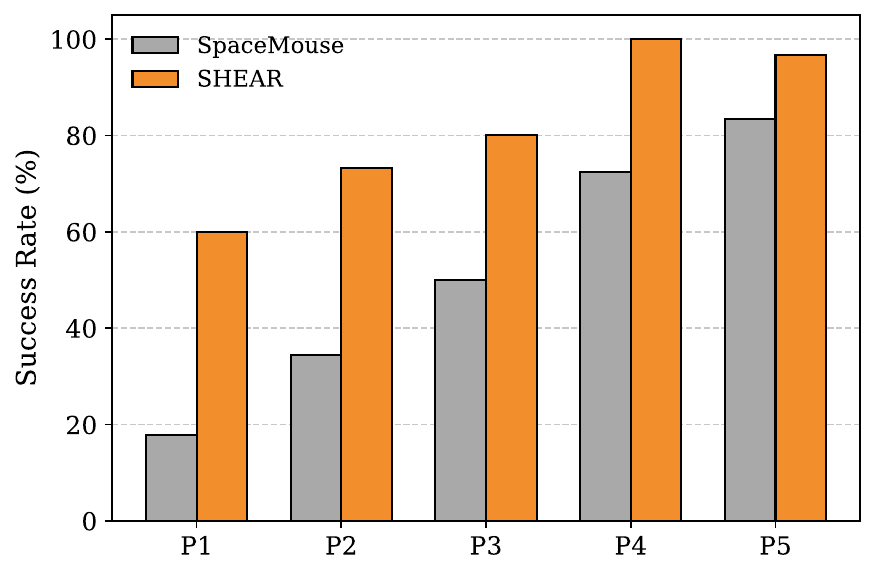}
    \caption{Per-participant demonstration success rate on 
tight-clearance wrapped Round pegs ($\mu_{high}$) (n=5 participants, 30 trials per 
interface), sorted by SpaceMouse baseline.}
    \label{fig:operator_sr}
\end{figure}

\paragraph{Results.}
SHEAR improved demonstration success for every participant 
(Fig.~\ref{fig:operator_sr}), raising overall success from 52\% 
to 82\% with gains of 13--57 percentage points.
\rev{AE.3/R3.2}{The improvement was consistent across all five
participants (one-sided sign test, $p=0.031$).} The gain held across participants of differing baseline 
skill, suggesting that the improvement comes from the force channel 
itself rather than operator-specific compensation.
Without force feedback, SpaceMouse operators could not anticipate
jamming and probed in random directions once stalled, while SHEAR
operators perceived rising resistance and adjusted the insertion
direction toward lower resistance;
Section~\ref{sec:insertion_behavior} quantifies this difference
with the Stall Contact Ratio.

\subsection{Downstream Policy Evaluation}
\label{sec:exp_policy}

\begin{table*}[ht!]
\centering
\caption{Autonomous policy success rate (SR) and maximum contact force $f_{\max}$ (N) across the full object set. SHEAR produces higher SR and lower $f_{\max}$ across $\mu_{high}$ objects. Bold indicates best in column.}
\label{tab:results}
\setlength{\tabcolsep}{3pt}
\begin{tabular}{ll ccc ccc ccc}
\toprule
\multirow{2}{*}{Method} & \multirow{2}{*}{Metric}
    & \multicolumn{3}{c}{Round, $\mu_{low}$}
    & \multicolumn{3}{c}{Round, $\mu_{high}$}
    & \multicolumn{3}{c}{Rect, $\mu_{high}$} \\
\cmidrule(lr){3-5} \cmidrule(lr){6-8} \cmidrule(lr){9-11}
& & 8mm & 12mm & 16mm & 8mm & 12mm & 16mm
  & 8mm$^\dagger$ & 12mm$^\dagger$ & 16mm$^\dagger$ \\
\midrule
\multirow{2}{*}{Sim-RL}
& SR (\%) $\uparrow$
    & 90.00 & 70.00 & 50.00
    & 60.00 & 15.00 & 25.00
    & 50.00 & 25.00 & 15.00 \\
& $f_{\max}$ (N) $\downarrow$
    & 6.46\tiny{$\pm$3.57} & 8.20\tiny{$\pm$5.36} & 12.06\tiny{$\pm$6.37}
    & 10.24\tiny{$\pm$4.84} & 14.64\tiny{$\pm$4.12} & 14.00\tiny{$\pm$4.51}
    & 12.56\tiny{$\pm$5.64} & 15.99\tiny{$\pm$3.50} & 16.20\tiny{$\pm$3.64} \\
\midrule
\multirow{2}{*}{BC-SM}
& SR (\%) $\uparrow$
    & \textbf{100.00} & 75.00 & \textbf{85.00}
    & 65.00 & 45.00 & 55.00
    & 55.00 & 25.00 & 20.00 \\
& $f_{\max}$ (N) $\downarrow$
    & 4.58\tiny{$\pm$1.13} & 6.23\tiny{$\pm$4.87} & \textbf{7.07}\tiny{$\pm$3.92}
    & 9.85\tiny{$\pm$4.11} & 11.86\tiny{$\pm$5.34} & 10.06\tiny{$\pm$4.98}
    & 12.68\tiny{$\pm$5.03} & 15.54\tiny{$\pm$3.50} & 15.97\tiny{$\pm$3.17} \\
\midrule
\multirow{2}{*}{BC-SHEAR}
& SR (\%) $\uparrow$
    & 95.00 & \textbf{90.00} & 80.00
    & \textbf{80.00} & \textbf{70.00} & \textbf{85.00}
    & \textbf{90.00} & \textbf{50.00} & \textbf{40.00} \\
& $f_{\max}$ (N) $\downarrow$
    & \textbf{4.47}\tiny{$\pm$1.93} & \textbf{5.40}\tiny{$\pm$4.36} & 7.47\tiny{$\pm$3.27}
    & \textbf{7.99}\tiny{$\pm$3.55} & \textbf{9.15}\tiny{$\pm$4.08} & \textbf{7.17}\tiny{$\pm$4.84}
    & \textbf{8.86}\tiny{$\pm$4.01} & \textbf{13.62}\tiny{$\pm$4.46} & \textbf{14.02}\tiny{$\pm$4.62} \\
\midrule
\multicolumn{11}{@{}l}{\footnotesize $^\dagger$ 5-DOF control
(yaw pre-set), 15\,N force limit, no rectangular-peg demos
collected.} \\
\bottomrule
\end{tabular}
\end{table*}
\paragraph{Setup.}
We compare three policies: the sim-trained policy before refinement
(\textbf{Sim-RL}), and two BC-refined variants using either
SpaceMouse (\textbf{BC-SM}) or SHEAR (\textbf{BC-SHEAR}).
Both BC variants are fine-tuned on 30 demonstrations collected
exclusively on Round-8, $\mu_{high}$ at a single hole location;
no other object or location is seen during demonstration. All
demonstrations were collected by the same expert operator,
proficient with both interfaces, to control for skill differences.
\revtwo{R1}{Both sets contain only successful insertions.}
Fine-tuning follows Section~\ref{sec:bc} with identical
hyperparameters across conditions.

Each policy is evaluated for 20 trials per object across all
9 objects. The holes are distributed across a $20{\times}20$\,cm
workspace area. For each trial, the end-effector is moved above the
selected hole, simulating an upstream localization pipeline. The
policy starts from the initial offset distribution defined in
Section~\ref{sec:sim} and receives the hole position with
$\pm$1\,mm observation noise to simulate visual pose estimation
error. All evaluation hole locations are unseen during demonstration
collection; generalization across the workspace is inherited from
the sim-trained policy. A hardware safety limit of 18\,N terminates
the controller; episodes are scored as failures at a stricter
evaluation threshold of 10\,N for round and 15\,N for rectangular
pegs. 
Rectangular pegs are evaluated with yaw pre-aligned, since round-peg
demonstrations contain no yaw-search behavior, leaving
non-axisymmetric friction and edge-corner contact as the unseen
effects under evaluation.

\begin{figure}[ht!]
    \centering
    \includegraphics[width=\linewidth]{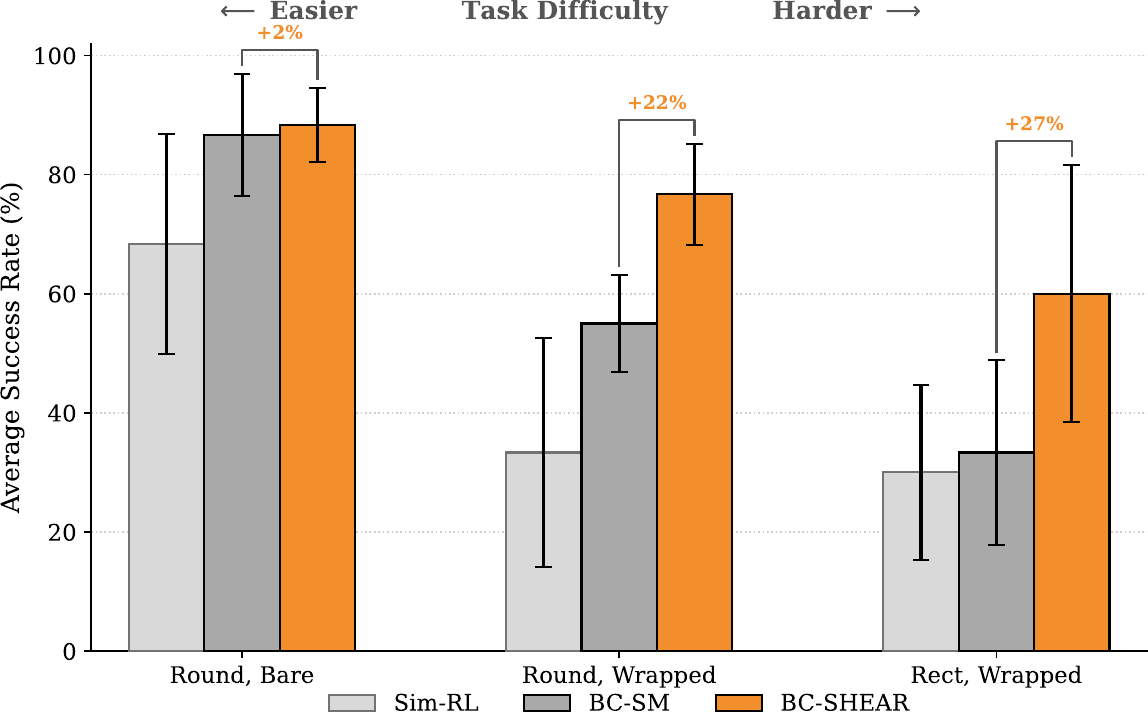}
    \caption{Policy success rate by object group. Sim-RL collapses once friction is 
introduced; BC-SM partially recovers; BC-SHEAR recovers further 
and transfers to rectangular geometry unseen during demonstration 
collection. Orange annotations show BC-SHEAR improvement over 
BC-SM.}
    \label{fig:experiment2}
\end{figure}

\paragraph{Results.}
Results show that BC-SHEAR improves success rate over BC-SM across
all object groups while achieving lower peak contact forces on all
6 high-friction conditions where force regulation is critical for
insertion (Fig.~\ref{fig:experiment2}, Table~\ref{tab:results}).
Both BC variants reach all unseen hole positions regardless of the
demonstration interface; the remaining differences reflect
contact-phase behavior.

On Round, $\mu_{low}$  (closest to simulation), Sim-RL transfers with moderate degradation, and both BC variants improve to above 85\%, showing that force feedback provides no additional benefit under low friction.

Once high-friction, stick-slip conditions (absent from simulation training) are introduced (Round,
$\mu_{\mathrm{high}}$), the sim-trained policy averages 33\%
success rate, dropping to as low as 15\% on 12 mm.
Fine-tuning on SpaceMouse demonstrations
partially recovers performance, but BC-SHEAR outperforms BC-SM by
approximately 22\% on average, with the largest gain at 16\,mm
where BC-SHEAR reaches 85\% against 55\% for BC-SM. 
This advantage carries over to an unseen geometry family
(Rect, $\mu_{\mathrm{high}}$) absent from the demonstration set
entirely: BC-SHEAR achieves 90\% on 8 mm against 55\% for BC-SM,
with an average improvement of approximately 27\%, confirming
generalization of force-compliant corrections to non-axisymmetric
contact.
\revtwo{R1}{On these pegs BC-SM leaves the success rate of Sim-RL nearly
unchanged (30\% to 33\%), whereas BC-SHEAR doubles it to 60\%.}

\begin{table}[ht!]
\centering
\caption{Autonomous policy success rate and maximum contact force 
by BC fine-tuning objective (MSE, AWAC) on Round, 
$\mu_{high}$. Bold indicates best in column.}
\label{tab:results_objectives}
\setlength{\tabcolsep}{3pt}
\begin{tabular}{ll ccc}
\toprule
\multirow{2}{*}{Method} & \multirow{2}{*}{Metric}
    & \multicolumn{3}{c}{Round, wrapped} \\
\cmidrule(lr){3-5}
& & 8mm & 12mm & 16mm \\
\midrule
\multirow{2}{*}{\begin{tabular}[c]{@{}l@{}}MSE\\(SM)\end{tabular}}
& SR (\%) $\uparrow$ & 80.00 & 60.00 & 70.00 \\
& $f_{\max}$ (N) $\downarrow$
    & 6.95\tiny{$\pm$3.43} & 10.29\tiny{$\pm$5.59}
    & 7.53\tiny{$\pm$4.25} \\
\midrule
\multirow{2}{*}{\begin{tabular}[c]{@{}l@{}}MSE\\(SHEAR)\end{tabular}}
& SR (\%) $\uparrow$
    & \textbf{90.00} & \textbf{75.00} & \textbf{90.00} \\
& $f_{\max}$ (N) $\downarrow$
    & \textbf{6.34}\tiny{$\pm$2.85} & \textbf{8.88}\tiny{$\pm$5.37}
    & \textbf{6.07}\tiny{$\pm$3.62} \\
\midrule
\midrule
\multirow{2}{*}{\begin{tabular}[c]{@{}l@{}}AWAC\\(SM)\end{tabular}}
& SR (\%) $\uparrow$ & 65.00 & 70.00 & 45.00 \\
& $f_{\max}$ (N) $\downarrow$
    & 9.07\tiny{$\pm$4.21} & 9.28\tiny{$\pm$4.83}
    & 11.52\tiny{$\pm$4.92} \\
\midrule
\multirow{2}{*}{\begin{tabular}[c]{@{}l@{}}AWAC\\(SHEAR)\end{tabular}}
& SR (\%) $\uparrow$
    & \textbf{85.00} & \textbf{80.00} & \textbf{65.00} \\
& $f_{\max}$ (N) $\downarrow$
    & \textbf{8.10}\tiny{$\pm$2.59} & \textbf{7.33}\tiny{$\pm$3.56}
    & \textbf{8.94}\tiny{$\pm$4.45} \\
\bottomrule
\end{tabular}
\end{table}
\begin{figure}[t]
  \centering
  \begin{tabular}{@{}c@{\hspace{4pt}}c@{}}
    \begin{subfigure}[t]{0.23\textwidth}
      \centering
      \includegraphics[width=\linewidth]{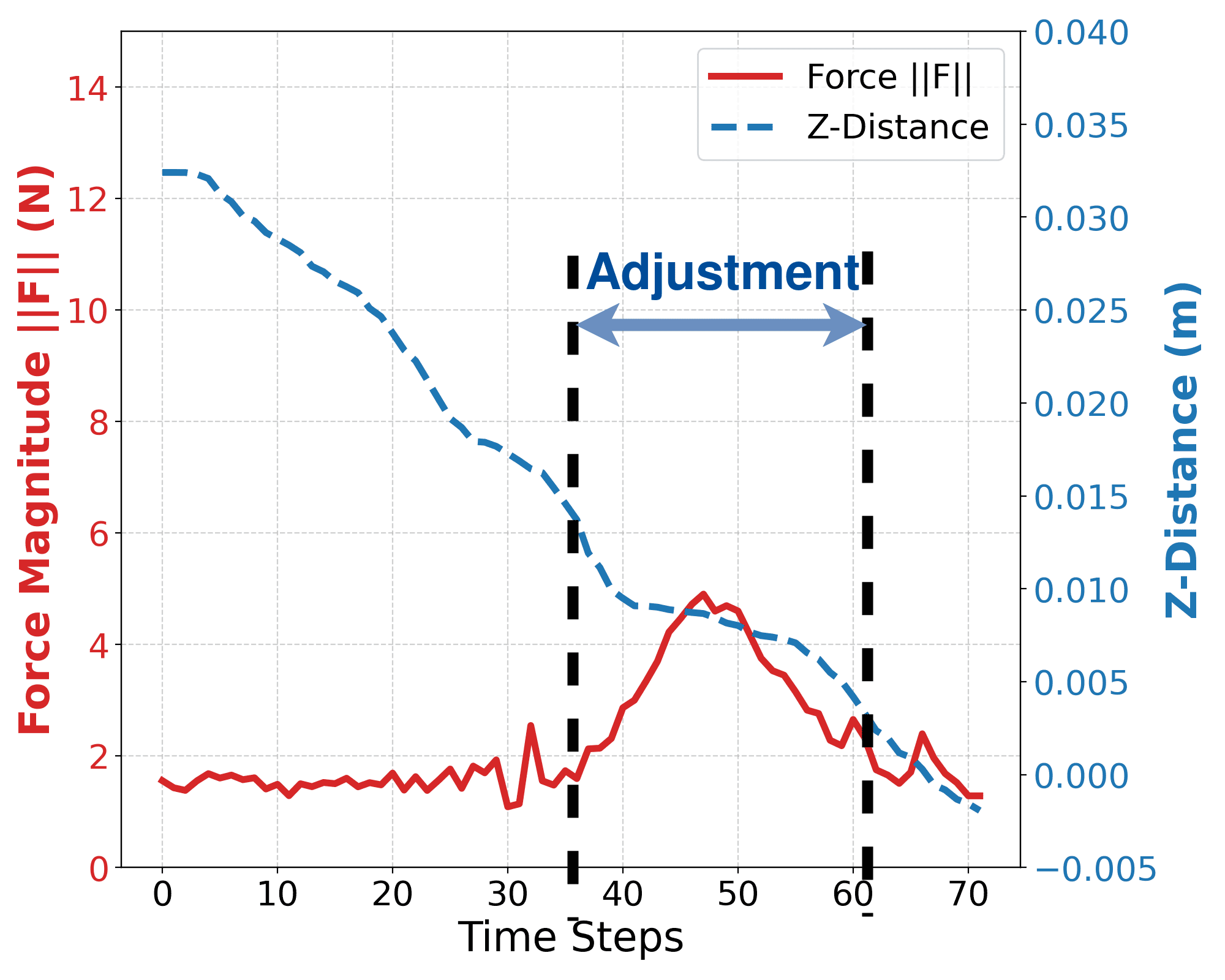}
      \caption{SHEAR demonstration}
      \label{fig:trace_shear_demo}
    \end{subfigure} &
    \begin{subfigure}[t]{0.23\textwidth}
      \centering
      \includegraphics[width=\linewidth]{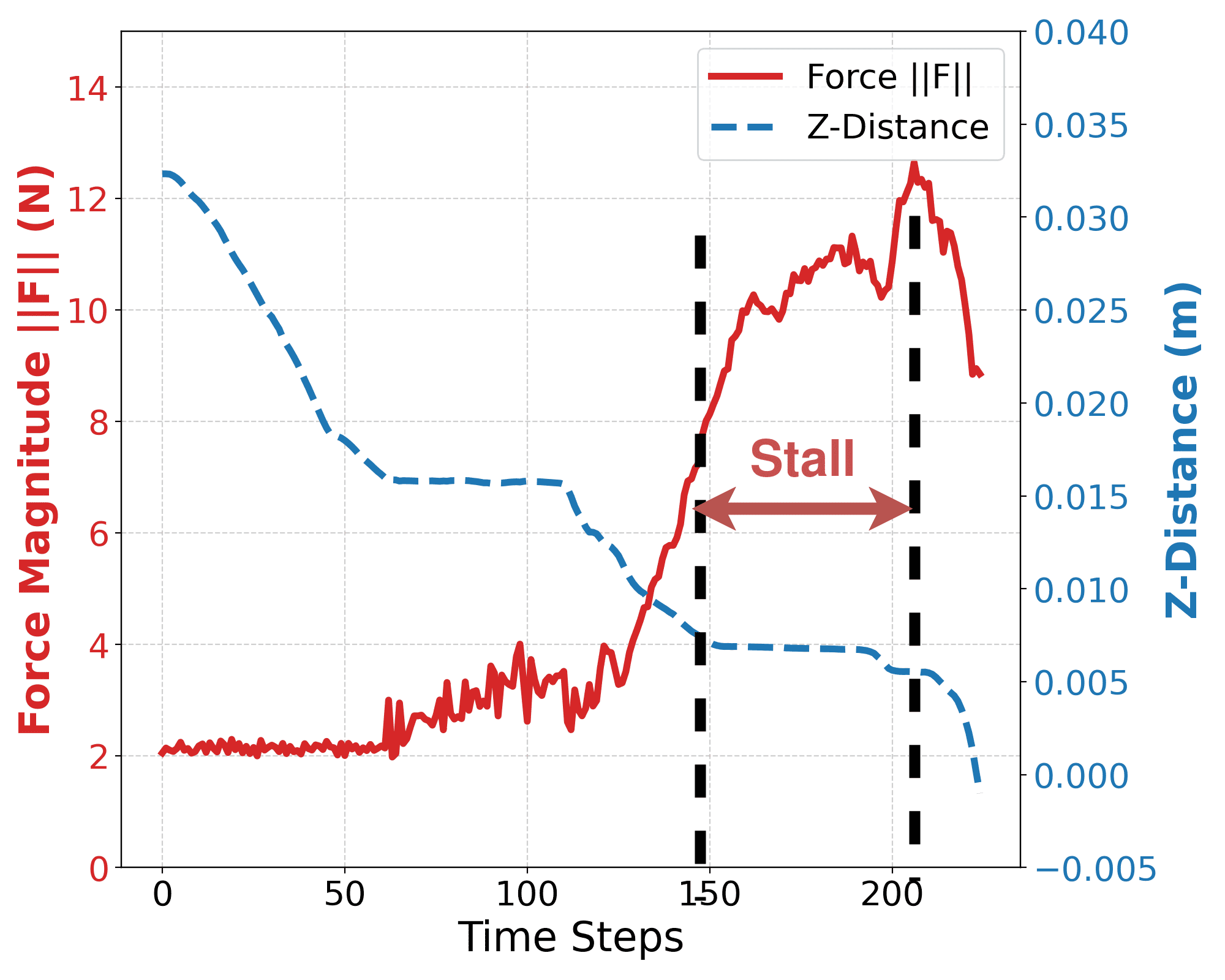}
      \caption{SM demonstration}
      \label{fig:trace_sm_demo}
    \end{subfigure} \\[6pt]
    \begin{subfigure}[t]{0.23\textwidth}
      \centering
      \includegraphics[width=\linewidth]{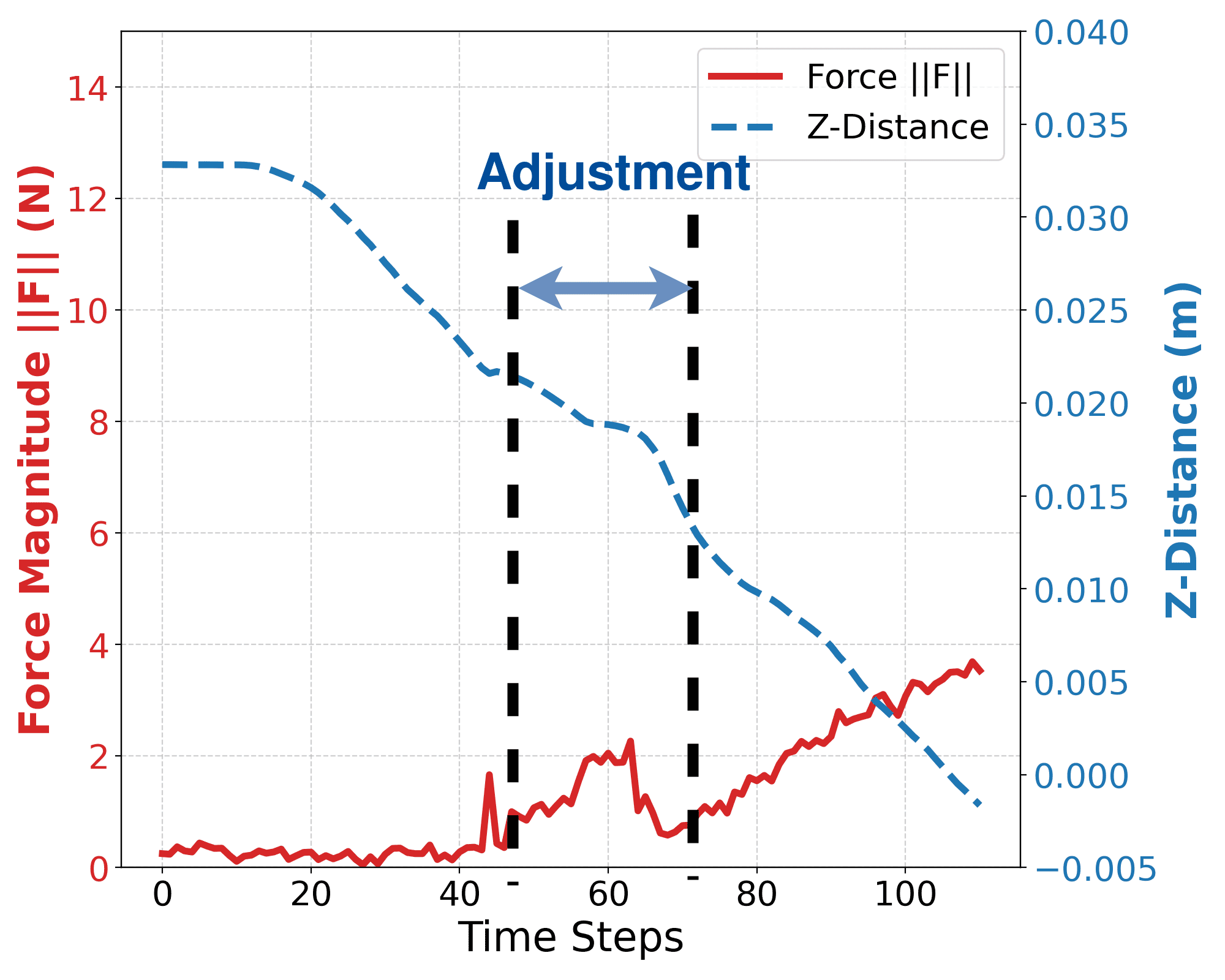}
      \caption{BC-SHEAR policy rollout}
      \label{fig:trace_shear_policy}
    \end{subfigure} &
    \begin{subfigure}[t]{0.23\textwidth}
      \centering
      \includegraphics[width=\linewidth]{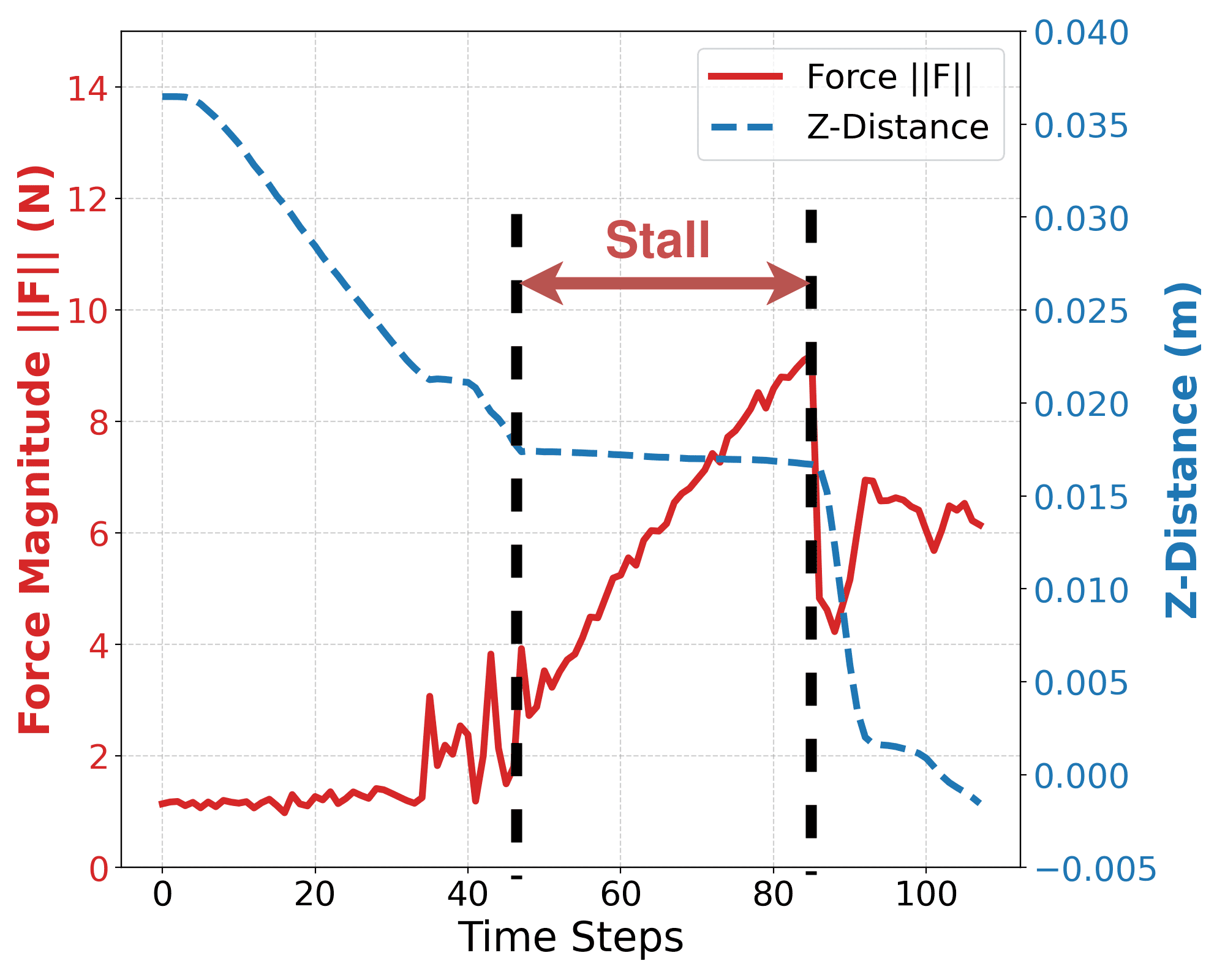}
      \caption{BC-SM policy rollout}
      \label{fig:trace_sm_policy}
    \end{subfigure}
  \end{tabular}
  \caption{Force magnitude and TCP z-displacement over time on 
Round-8, $\mu_{high}$. When insertion depth plateaus, 
\emph{adjustment} (left, SHEAR) reduces contact force while 
\emph{stall} (right, SpaceMouse) accumulates it. Both patterns 
appear in human demonstrations (top) and policy rollouts (bottom).}
\label{fig:force_traces}
\end{figure}
\subsection{Generality across Learning Objectives}
\label{sec:exp_objectives}

To verify that the SHEAR advantage is not specific to the NLL
objective used in Section~\ref{sec:exp_policy}, we repeat the
fine-tuning with Mean Squared Error (MSE) regression and AWAC~\cite{nair2020awac} using the
same demonstration sets, and evaluate all six policies
($\{\text{NLL, MSE, AWAC}\} \times \{\text{SM, SHEAR}\}$) under
identical conditions on Round, $\mu_{high}$
(Table~\ref{tab:results_objectives}; NLL results from
Table~\ref{tab:results}).

BC-SHEAR outperforms BC-SM under all three objectives on 
high-friction conditions, confirming that within the BC 
fine-tuning regime, the improvement originates in the 
demonstration data rather than the choice of training recipe.

\begin{table}[t]
  \centering
  \caption{Stall Contact Ratio (SCR) at demonstration and policy 
levels, computed across high-friction conditions ($\mu_{\text{high}}$) 
on NLL-trained policies. Higher SCR indicates more frequent 
stalling.}
  \label{tab:scr}
  \begin{tabular}{lccc}
    \toprule
    & Demo & Policy (all) & Policy (successful) \\
    \midrule
    SHEAR  & \textbf{0.0041} & \textbf{0.0854} & \textbf{0.0124} \\
    SM     & 0.0386 & 0.1412 & 0.0256 \\
    Sim-RL & ---   & 0.1726 & 0.0070 \\
    \bottomrule
  \end{tabular}
\end{table}
\subsection{Insertion Behavior Analysis}
\label{sec:insertion_behavior}

While BC-SHEAR achieves lower peak contact forces than BC-SM
across all high-friction conditions (Table~\ref{tab:results}),
force values alone do not fully explain the failure behavior in
high-friction insertion. For example, on Rect-16, $\mu_{high}$,
peak force drops by only 12\% yet success rate doubles from 20\%
to 40\%.

The dominant failure mode across both human demonstrations and
policy rollouts is stalling: sustained high contact force with no
insertion progress (Fig.~\ref{fig:force_traces}). The directional
adjustments described in Section~\ref{sec:exp_operator} are
encoded as state-action pairs in SHEAR demonstrations, enabling
the fine-tuned policy to learn them, while
\revtwo{R1}{the successful but suboptimal} SpaceMouse
demonstrations lack such corrective patterns and produce policies
that inherit the stalling behavior.

To quantify stalling behavior at both demonstration and policy
levels, we introduce the Stall Contact Ratio (SCR) as the
fraction of contact-phase frames with force above $F_{\mathrm{th}}$
and TCP displacement below $\epsilon_x$:
\begin{equation}
\mathrm{SCR} = \frac{1}{T} \sum_{t=1}^{T} \mathbf{1}\bigl[\,
\|F_t\| > F_{\text{th}} \;\wedge\; \|\Delta p_t\| < \epsilon_x
\,\bigr],
\end{equation}
where $F_{\text{th}} = 10$\,N and
$\epsilon_x = 0.1$\,mm. Policy-level SCR is
computed on NLL-trained policies across high-friction conditions
(Round and Rect, $\mu_{high}$).

Table~\ref{tab:scr} reports SCR at both levels. At the
demonstration level, the gap is striking: SHEAR demonstrations
achieve just 0.004 SCR, a notable 89\% reduction compared to
SpaceMouse demonstrations at 0.039, even though both interfaces
yield successful demonstrations. At the policy level, SCR follows
the same ordering as success rate: Sim-RL (0.173) $>$ BC-SM
(0.141) $>$ BC-SHEAR (0.085), with BC-SHEAR achieving 40\% lower
SCR than BC-SM and 51\% lower than Sim-RL. The demo-level
difference partially transfers to the policy level, confirming
that demonstration quality directly shapes policy behavior. The
reduced gap likely reflects the limitations of our lightweight BC
fine-tuning; better utilization of human demonstration data is a
direction for future work.

Among successful insertions, BC-SHEAR maintains the lowest SCR
(0.012) than BC-SM (0.026), a 52\% reduction in stalling compared to BC-SM. 
Sim-RL reaches 0.007, but its
rare successes largely rely on favorable initial alignment rather
than active force adaptation.

\section{Conclusion}
\label{sec:conclusion}
\rev{AE.1/R19.1}{We presented SHEAR, a compressive force rendering mechanism
that extends the SpaceMouse with a kinesthetic loop through a low-cost,
portable, robot-agnostic 1-DOF haptic knob: the operator controls the
progression and feels the contact resistance on the same knob.}
\rev{AE.3/R19.2}{On high-friction insertion}, both the demonstrations
collected with SHEAR and the policies fine-tuned on them outperform their
SpaceMouse counterparts, with 25\% higher policy success at lower contact
forces, consistently across unseen sizes, cross-sections and three behavioral
cloning objectives; the proposed SCR metric shows that the force-regulated
behaviour transfers from the demonstrations to the policy, reducing stalling
by 40\%.

\textbf{Limitations and future work.}
\rev{AE.3/R2.1/R3.1/R6.1/R19.2}{SHEAR is validated on high-friction peg-in-hole
insertion and renders the translational contact force along the commanded
direction. Rendering the rotational wrench as well would extend it to
torque-dominated tasks such as threaded fastening and test its generalization
across a wider range of assembly tasks.} \rev{R2.2}{In addition, the
compliant behaviour is currently injected through offline BC on SHEAR
demonstrations; extending SHEAR to online correction and human-in-the-loop
reinforcement learning, which correct the robot directly at its failures and
for which visual feedback alone is insufficient in contact-rich cases, is a
natural next step.}

\bibliographystyle{IEEEtran}
\bibliography{IEEEabrv,references}

\end{document}